\documentclass[pdflatex,sn-apa]{sn-jnl}
\usepackage{graphicx}
\usepackage{booktabs}
\usepackage{array}
\usepackage{amsmath,amssymb}
\usepackage{xcolor}
\usepackage{placeins}

\usepackage[title]{appendix}
\usepackage[T1]{fontenc}
\usepackage{lmodern}
\usepackage{CJKutf8}
\newcommand{\jp}[1]{\begin{CJK}{UTF8}{min}#1\end{CJK}}
\newcommand{\ews}{EWS}
\begin{document}

\title[Cross-Crisis Transfer in Japanese Economic Text]{When Evaluation Controls Overturn a Registered Result: Cross-Crisis Transfer in Japanese Economic Text}

\author*[1]{\fnm{Masahiro} \sur{Suzuki}}\email{research@msuzuki.me}
\affil*[1]{\orgname{Amova Asset Management Co., Ltd.}, \orgaddress{\city{Tokyo}, \country{Japan}}}

\abstract{Whether training data from a past crisis helps classify text from
a new one depends on the evaluation design. We study this on
Japan's Economy Watchers Survey (26.5 years, 347K instances),
inferring each respondent's own five-level judgment of current
conditions. Our registered crisis-coverage hypothesis passed
under an instance holdout, where training shared the target event
and sizes were unequal. That advantage does not survive
established controls. At matched sizes and label distributions,
it no longer clears the registered bar; with the target event
also held out, crisis-era data clears it in no comparison we ran,
for two encoders, in both directions between the global financial
crisis and COVID-19, under primary fixed or 2019-selected
recipes. Whether the ranking reverses is
recipe-conditional: recent data leads under the primary recipes,
but under the selected ones its advantage is not established
after multiplicity adjustment, nor with pre-2020 training alone.
Similarly, small label budgets can
look insufficient because they receive fewer optimizer steps.
Updating with newly arriving labels helps in the acute phase of
the shock, but the evidence does not extend to a general update
schedule. A
prespecified check on the survey's outlook task does not confirm
the pattern: there, the instance-holdout advantage itself does
not clear the bar.}


\maketitle

\section{Introduction}
Text classifiers are routinely trained on one period and deployed
in another, and this temporal misalignment costs accuracy
\citep{luu-etal-2022-time, lazaridou2021mind,
rottger-pierrehumbert-2021-temporal-adaptation}. The standard
remedy is freshness: retrain on the most recent data. An appealing
alternative for economic text is \emph{regime coverage}: curate
training data that spans past crises, so the model has already
seen descriptions of worsening conditions. Different crisis
causes need not rule out transferable classification cues; whether
that coverage outweighs newer examples is an empirical question.
It is also a practical one: when a new shock begins, labeled text
from it does not yet exist, and one must choose what to train on
among the most recent ordinary years, an archive from an earlier
crisis, or a mixture of the two.

\begin{figure}[t]
  \centering
  \includegraphics[width=0.62\textwidth]{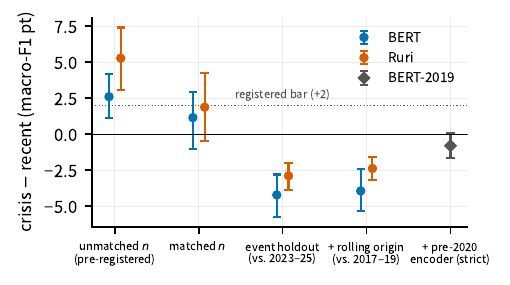}
  \caption{The registered crisis-minus-recent advantage under
  progressively stricter protocols with the primary fixed recipes
  (macro-F1 pt, 95\% CIs). From left to right: the registered
  instance holdout, where training may include the evaluated
  shock events and training sizes are unequal (unmatched $n$);
  the same comparison with training sets matched in size and
  label distribution (matched $n$); event holdout, which also
  excludes the target event from training; rolling origin, which
  further restricts training to data from before 2020; and
  strict replay (gray diamond), which also uses an encoder
  pretrained on text from before 2020. At matched sizes the
  advantage no longer clears
  the registered two-point bar (dotted), event holdout reverses
  it, rolling
  origin keeps the reversal, and the strict replay
  agrees in direction only. Stages differ
  in comparator years, conditions, encoder and seeds (instance
  holdout: comment-level CI of the registered analysis; matched
  $n$: three seeds; event holdout and rolling origin: five seeds,
  month-clustered CIs), so they do not form an additive causal
  decomposition. Recipes selected on 2019 data:
  Table~\ref{tab:seedext}}
  \label{fig:decomp}
\end{figure}

The answer can depend on how the comparison is evaluated, in at
least three ways. First, a split that holds out test
\emph{instances} at random leaves the tested shock in the training
data, so a crisis-era training set can be credited for having seen
the very event it is tested on. Holding out whole events is
established practice in rumor and crisis classification
\citep{nguyen2017robust, kochkina-etal-2018-one}, and
rolling-origin evaluation further restricts training to data that
precede the test period \citep{tashman2000out}. Second, training
sets drawn from different periods differ in size and label
distribution unless both are matched, and either difference can
change a comparison by itself. Third, the result may depend on the
fine-tuning recipe, so it should also be checked under a recipe
selected on data that precede the test period. None of these
controls is new. This article documents how far one registered
conclusion moves when they are applied, one after another, to the
same comparison.

The testbed is the Economy Watchers Survey (\ews{}), a monthly
Cabinet Office survey in which
${\sim}2{,}000$ working respondents describe local economic
conditions in free text and rate them on a five-level ordinal scale
\citep{suzuki-sakaji-2025-ews}. Because the author of the
text assigns the label, the input--label relationship is observed
directly across 26.5 years of regime changes (deflation, the
2008--10 global financial crisis (GFC), COVID-19 and the
post-2022 inflationary turn), and the stream grows every month.

We initially hypothesized that covering past crises would help
classify comments from a new shock, and registered a comparison
on the survey's two macroeconomic shocks, the GFC and COVID-19.
The hypothesis passed its
registered bar (a lead of at least two macro-F1 points, with an
interval excluding zero) under an \emph{instance holdout}: test
instances were held out, but training could include the same
shock events, and training sets differed by up to $1.7\times$ in
size. The pass does not survive these established controls
(Fig.~\ref{fig:decomp}). With training sets matched in size and
label distribution, the comparison no longer clears the bar.
Under \emph{event holdout}, where the target event is also
excluded from training, crisis-era data clears it in no
comparison we ran. Under the primary fixed recipes the ranking
then reverses, with recent data leading, and the reversal
persists under \emph{rolling origin}, where training is further
restricted to data from before 2020; under recipes selected on
2019 data the reversal is not established
(Sect.~\ref{sec:rolling}).
Rather than a new splitting method, we contribute an empirical
case in which established controls change the supported
data-selection conclusion. The case bears on how a time-stamped
language resource is used for evaluation: the same corpus
supports different conclusions about which of its periods to
train on, depending on the split and the training controls.

We make three contributions:

\paragraph{(1) An evaluation-protocol suite for a 26.5-year
stream.}On the public \ews{} distribution
we define frozen
instance splits, event holdout, and rolling-origin replay over
347K respondent-labeled instances of a fixed ordinal task. A
strict variant uses an encoder predating the target
event, and the monthly extension makes post-release months a
prospectively contamination-limited test set
(Sects.~\ref{sec:data}--\ref{sec:setup}).

\paragraph{(2) A registered advantage that does not survive
established controls.}
The registered crisis-coverage hypothesis passes under instance
holdout. With sizes and label distributions matched it no longer
clears the registered bar, and with the target event also held
out crisis-era data clears it in no comparison we ran, under
either recipe set; the two controls contribute non-additively. The reversal
is recipe-conditional. Under the primary recipes, recent
non-crisis data leads in both directions for BERT and Ruri, and
in a forward replay using only pre-2020 training (a weaker
pre-2020 encoder agrees in direction only). Under the selected
recipes, the event-holdout estimates stay positive, with three
of four unadjusted intervals but none adjusted for four
comparisons excluding zero; the forward contrast is inconclusive
for both encoders, no difference between recipes is established,
and GFC mixtures do not establish an improvement
(Sects.~\ref{sec:crossshock}--\ref{sec:rolling}). A
second conclusion changes in the same way: under a fixed
two-epoch recipe, small label budgets can appear insufficient
because they receive fewer optimizer steps
(Sect.~\ref{sec:mixture}).

\paragraph{(3) A disclosed registration and reanalysis
trail.}
Each round froze gates and interpretation rules before running;
we report the failed hypothesis, amendments and narrowing
checks. All rounds reuse one evaluation set and are
registered reanalyses, not independent confirmations
(Sect.~\ref{sec:setup}, Table~\ref{tab:trail}; round-by-round record:
Online Resource~1, Sect.~S1).

\paragraph{Scope.}
The evidence comes from two macroeconomic shocks in one Japanese
survey, one ordinal task and two fine-tuned encoders. A
prespecified check on the survey's second task, the outlook
judgment, does not confirm the pattern there: the
instance-holdout advantage itself does not clear the bar
(Sect.~\ref{sec:future}). We present
it as a documented case, not as a rule: the ranking of training
sources may differ elsewhere, and we cannot identify what the
recent-data advantage consists of (Sect.~\ref{sec:source}). What we
offer to other settings is the set of controls, not the ranking.

\section{Related Work}\label{sec:related}
\paragraph{Temporal misalignment and drift.}
Degradation from temporal misalignment is well documented
\citep{luu-etal-2022-time, lazaridou2021mind}, but task-dependent
\citep{agarwal-nenkova-2022-temporal}, uneven
\citep{ushio-camacho-collados-2024-systematic}, and not reliably
fixed by temporal domain adaptation
\citep{rottger-pierrehumbert-2021-temporal-adaptation}; replaying
older data stays essential for continual pretraining
\citep{li-etal-2025-ticlm}. Diachronic work detects lexical
semantic change \citep{hamilton-etal-2016-diachronic,
schlechtweg-etal-2020-semeval} but rarely ties it to supervised
degradation (cf.\ \citealp{margatina-etal-2023-dynamic}). Closest
to us, \citet{justen-etal-2022-time} find comment classifiers
trained before COVID-19 failing abruptly on pandemic comments; we
reproduce this event-concentrated failure over a far longer
horizon and show that the instance-level conclusion does not
survive holding out entire economic events.

\paragraph{Contamination, streaming, and data selection.}
Post-cutoff evaluation is an established contamination probe
\citep{white2024livebench}, though post-cutoff \emph{drops} are a
fragile signal \citep{testoftime2025} and LLMs' sense of time is
poorly calibrated \citep{zhao-etal-2024-set}. Our protocols
instantiate, for a labeled NLP stream, tools from stream learning:
rolling-origin evaluation \citep{tashman2000out}, prequential
assessment \citep{dawid1984prequential, gama2014survey}, and drift
adaptation \citep{bifet2007learning}.
Adapting a classifier to a shifted class prior is the classical
label-shift problem \citep{saerens2002adjusting,
lipton2018detecting, alexandari2020maximum, garg2020unified};
logit adjustment is its training-time counterpart
\citep{menon2021logit}. Our \textsc{prior-corr} control
(Sect.~\ref{sec:setup}) is an uncalibrated
one-shot instance; our resampling controls shift class-conditional
text frequencies, not $p(y)$ alone. Surveys of out-of-distribution
(OOD) generalization treat time as one axis among many
\citep{yang-etal-2023-distribution}; data-selection work shows
composition can matter more than volume
\citep{feuer2023distributionally}; event-held-out evaluation is
established in rumor and crisis classification
\citep{nguyen2017robust, kochkina-etal-2018-one}.
\citet{alba-etal-2025-towards} select temporally representative
annotation samples using time-series clustering;
\citet{liu-etal-2025-scaling-temporal} average experts trained
on different temporal domains. Our case study asks how event
holdout and training controls change the comparison between
crisis coverage and recency, including matched archive mixtures;
it does not benchmark temporal model-merging methods.

\section{The \ews{} Testbed}\label{sec:data}
Each month since January 2000, ${\sim}2$,000
respondents in economically exposed occupations (retail, food
service, taxi drivers, manufacturers, employment agencies) rate
\emph{current} economic conditions relative to three months
earlier on a five-level ordinal scale (\jp{◎} better, \jp{○}
slightly better, \jp{□} unchanged, \jp{▲} slightly worse,
\jp{×} worse) and write a free-text comment in Japanese giving
the reason. The same respondent produces both text and label,
with no third-party annotation. The published comments are
anonymized and carry no respondent identifiers. The five-level categories and comparison
frame are unchanged since 2000. For instance, a shopping-district
representative writes in June 2017
\jp{客の様子が}\allowbreak\jp{これまでと変わらず、}\allowbreak\jp{平々凡々な}\allowbreak\jp{反応である。}
(``Customers are unchanged from before, an utterly ordinary
response''; \jp{□}); in April 2020 one writes
\jp{新型コロナウイルスの}\allowbreak\jp{影響により}\allowbreak\jp{壊滅的な}\allowbreak\jp{状況となっている。}
(``The impact of the novel coronavirus has left conditions
devastated''; \jp{×}). Administration has not been constant in every respect: the
panel grew to its current size over 2000--2001, published
comments were retroactively orthography-normalized in 2017, and
the earliest questionnaires' exact wording and response mode are
undocumented (Sect.~S4), so linguistic drift
cannot be fully separated from changes in administration.

We use the public Hugging Face distribution
\citep{suzuki-sakaji-2025-ews}, redistributed under CC~BY~4.0 (extended monthly; the pinned snapshot and the data flow are in
Online Resource~1, Sects.~S3
and~S4): 347{,}490
current-conditions instances from January 2000 to June 2026.
The label distribution is
heavily imbalanced (\jp{□} 43.1\%, \jp{◎} 2.1\%) and shifts
sharply in crises, motivating macro-F1 and label-distribution control
throughout.

\paragraph{Frozen evaluation split.}
Before constructing any training pool, we sample up to 200
instances per calendar month (58{,}957 in total) with a fixed seed
as a frozen evaluation set; training conditions draw only from the
remaining pool of 288{,}533. The split predates all main
experiments and is identical throughout; overlap is small (1.3\%
verbatim duplicates, 0.09\% same-month). The survey is a fixed
respondent panel (85.7\% of region $\times$ occupation cells
persist from month to month), so instance splits do not separate
respondents.

\section{Experimental Setup}\label{sec:setup}
\paragraph{Models.}
We fine-tune two Japanese encoders differing in architecture,
size, and pretraining: BERT-base Japanese v3
(\texttt{cl-tohoku/bert-base-japanese-v3}) and Ruri-v3-310m
(\texttt{cl-nagoya/ruri-v3-310m}, a ModernBERT-Ja-310m backbone
\citep{sbintuitions2025modernbert}
tuned for retrieval, used here as a plain sequence encoder), with
batch size 128, 2 epochs, max length 128, and seeds
$\{42,43,44\}$ (seeds also vary the training sample); we report
seed means. The primary fixed recipes use $3{\times}10^{-5}$ for
BERT and $1{\times}10^{-5}$ for Ruri, the rates that most often
scored best in the ModernBERT-Ja developers' benchmarks for each
backbone \citep{sbintuitions2025modernbert}; they are reference
settings, not EWS optima. Later checks select one recipe per
encoder on 2019 for the forward comparison and reuse it for event
holdout (Sect.~\ref{sec:rolling}). Zero-shot LLMs are Qwen3-8B and
Qwen3-4B-Instruct-2507 \citep{qwen3-2025}, prompted in Japanese with the survey's
official answer options, scored by the argmax over the five
digit tokens' logits. Baselines: majority class,
sampling from the training label distribution, and character
n-gram TF-IDF + logistic regression.

\paragraph{Training conditions.}
Every headline comparison matches the training conditions to one
another: each condition's training set is resampled to the same
size, $n{=}12{,}000$ (the largest size the most constrained
condition reaches), and to the same label distribution, so the
conditions differ in their training years but not in size or
label mix. Conditions are named by their training years. The main comparisons use \texttt{crisis}
(2008--10~$\cup$~2020, the pre-registered composition),
\texttt{recent\_noncrisis} (2023--25), \texttt{crisis\_gfc}
(2008--10), \texttt{crisis\_covid} (2020--21) and, for forward
comparisons, \texttt{recent\_pre\_covid} (2017--19);
Table~\ref{tab:crossshock} gives the training years of the
others. The shock \emph{events} are the GFC (2008--2010)
and COVID (2020--2021); a condition is \emph{event-held-out} for a
test year if its training years contain no part of that event.
\emph{Recency} here is operational: data collected near the
target period may share its panel, occupations and
writing style as well as its economic conditions
(Sect.~\ref{sec:source}).

\paragraph{A ladder of protocols.}
\emph{Event holdout} excludes the target event
from the fine-tuning data. \emph{Rolling origin} additionally
restricts that data to pre-2020. \emph{Strict replay} also uses
a Japanese encoder pretrained on a September 2019 Wikipedia dump,
with a documented pre-2020 cutoff, and computes the training
label distribution from pre-2020 data alone; a TF-IDF variant
has no pretraining at all. (Other conditions share a label
distribution from the full 2000--2026 \emph{training pool}, never
from frozen evaluation labels. Each class share is within 1.1
percentage points of its pre-2020 counterpart, and a
pre-2020-only replication reproduces the prequential contrasts;
Sect.~S6.1.)
Finally, \emph{prequential} replay simulates deployment:
after observing the first $k$ months of 2020 ($k \le 9$) we
retrain from the pretrained checkpoint on a year-stratified
pre-2020 base (\texttt{mixed\_pre\_covid}, 2000--19) plus the
observed months under a monthly labeling
budget $b \in \{50,100,250,\text{all}\}$ (``all'' ${\approx}$
1K/month at its natural label distribution, since label-mix
shift is part of deployment), evaluating only months
\emph{after} the last incorporated.

\paragraph{Controls.}
Prequential updating jointly changes text origin, sample size,
optimizer steps and class mix. We compare it with size-matched
pre-2020 additions and with fixed-step budget comparisons, which
separate labeling from optimizer budgets. Further controls probe
operational interactions and are not an additive causal
decomposition; an age curve evaluates the registered GFC window
relative to GFC-free windows.

\paragraph{Metrics and statistics.}
Macro-F1 (primary), accuracy, MAE, quadratic-weighted kappa, and
$\pm$1 accuracy (labels are ordinal).
To capture variation across observed months, headline CIs
use month-clustered bootstraps (10K resamples over
seed-averaged differences; 3-month moving-block variant as a
serial-correlation check). Equivalence claims use TOST ($\pm$1
macro-F1 point, 90\% CI); the margin was pre-specified in the
Round-2 freeze as half the original two-point superiority gate. To expose run uncertainty (seeds redraw both
training sample and optimizer randomness) we extend the headline
conditions to five seeds with a
month$\times$seed bootstrap (months resampled jointly across
conditions, runs independently within each); registered gates remain three-seed,
and five-seed estimates are the current best
(Table~\ref{tab:seedext}). Intervals quantify variation over
observed month clusters and sampled training runs, conditional on
each month's frozen comments; they cover neither within-month
comment-sampling uncertainty nor future shocks (our data contains
two). The month clusters are few (twelve in the 2020-only
analyses, nine in the $k{=}3$ prequential ones) and
each condition has at most five trained runs, so bootstrap
coverage is approximate. For orientation, full-stream macro-F1 across
the matched training conditions is 47.1--50.0 for Ruri and
43.8--47.4 for BERT, against 35.8--39.2 for TF-IDF, 20.2 for label
sampling and 12.0 for the majority class; 96--97\% of encoder
predictions fall within one level of the label.
Online Resource~1 gives the remaining condition definitions and
control protocols (Sect.~S2), the model
revisions, training configuration, compute and bootstrap
procedures (Sect.~S3), the ordinal metrics and baselines by
condition (Sect.~S5) and the prompts
(Sect.~S11); the results below can be read
without them.

\paragraph{Pre-registration and reanalysis.}\label{sec:prereg}
Gates, the pre-registered pass/fail criteria for each claim,
were frozen before each of nine rounds
(Table~\ref{tab:trail}); every round after the first also froze
an interpretation map committing each outcome to a specific
revision \emph{before} running. The registered crisis-coverage
hypothesis passed under instance holdout; later rounds tested
methodological concerns and reversed it. All reused one
evaluation set, so the reversal is a subsequent empirical
finding, not independent validation, and the error rate across
rounds is not controlled. A final registered
amendment (recorded as a ``repair'') lowered Ruri's primary rate
from $3{\times}10^{-5}$ to $1{\times}10^{-5}$; both recipes are
reported, and the change alters the strength of the evidence
rather than correcting a demonstrated defect (original-rate
results: Sect.~S7.1). The checks added after the registered analyses were complete and
their results known
(Sects.~\ref{sec:rolling}--\ref{sec:source}) and the
outlook-task check (Sect.~\ref{sec:future}) are
disclosed, bounded exceptions to the subsequent analysis lock,
not independent confirmations.

\section{Results}\label{sec:results}
\subsection{Losses concentrate at shocks}\label{sec:anatomy}
Across nine sliding three-year training windows and both encoders
(Table~\ref{tab:e1}), out-of-window
decay on ordinary years is mild, averaging 1--4 macro-F1 points
even one to two decades out of era. Losses instead concentrate at
the shocks: windows that do not overlap the event trail the best
overlapping window by up to 13 points on 2020 and up to 10 on
2008. The smallest gaps are at windows that border the
evaluation year within the same event: 2009--11 is within 0.4
points of the best window on 2008, and 2021--23 within 3.8 on
2020.
Degradation is not a gradual slide but an event-driven collapse
\citep[cf.][]{justen-etal-2022-time}, which is why training
composition at shocks matters. The March 2011 earthquake, the
obvious third candidate, produces no such trough on this task
(the matched-size BERT \texttt{recent\_noncrisis} model of
Sect.~\ref{sec:crossshock} scores 45.6, 46.5 and 45.9 on 2010, 2011
and 2012); the collapses are specific to the two macroeconomic
shocks.

\begin{table}[t]
  \centering\small
  \begin{tabular*}{\textwidth}{@{\extracolsep{\fill}}lcccccc@{\hspace{3pt}}}
    \toprule
    & \multicolumn{3}{c}{BERT} & \multicolumn{3}{c}{Ruri} \\
    \cmidrule{2-4}\cmidrule{5-7}
    Training window & ord. & 2008 & 2020 & ord. & 2008 & 2020 \\
    \midrule
    2000--02 & 45.0 & 42.9 & 45.0 & 46.7 & 45.3 & 48.6 \\
    2003--05 & 43.4 & 38.0 & 39.6 & 46.9 & 44.4 & 47.8 \\
    2006--08 & 47.2 & 47.4\rlap{$^\dagger$} & 47.3 & 48.9 & 51.3\rlap{$^\dagger$} & 50.3 \\
    2009--11 & 47.3 & 47.4\rlap{$^\dagger$} & 50.4 & 48.5 & 50.9\rlap{$^\dagger$} & 52.4 \\
    2012--14 & 44.7 & 40.3 & 39.8 & 48.6 & 43.1 & 46.0 \\
    2015--17 & 44.1 & 39.1 & 39.1 & 48.2 & 41.5 & 45.2 \\
    2018--20 & 46.8 & 44.7 & 52.2\rlap{$^\dagger$} & 50.2 & 45.8 & 56.8\rlap{$^\dagger$} \\
    2021--23 & 48.1 & 45.8 & 51.0\rlap{$^\dagger$} & 50.7 & 48.0 & 53.0\rlap{$^\dagger$} \\
    2024--26 & 46.7 & 44.5 & 45.2 & 50.3 & 47.7 & 47.7 \\
    \bottomrule
  \end{tabular*}
  \caption{Sliding three-year training windows (macro-F1
  $\times$100, three-seed means). Rows are training windows and
  columns are evaluation years: the shock years 2008 and 2020,
  and ``ord.'', the mean over ordinary evaluation years
  (all years except 2008--10 and 2020--21) outside the training
  window. Each window is a sample of up
  to 30{,}000 instances at its natural label distribution
  (16{,}921--30{,}000), so the windows are not matched in size or
  label distribution; the matched comparisons are in
  Table~\ref{tab:crossshock}. $^\dagger$: the window overlaps the event of
  that column (GFC 2008--10, COVID 2020--21). The last window ends
  in June 2026}
  \label{tab:e1}
\end{table}

\begin{table*}[t]
  \centering\small
  \setlength{\tabcolsep}{4pt}
  \begin{tabular}{@{}lcccccc@{}}
    \toprule
    & \multicolumn{3}{c}{BERT} & \multicolumn{3}{c}{Ruri} \\
    \cmidrule(lr){2-4}\cmidrule(lr){5-7}
    Training condition & 2020 & 2008--09 & all & 2020 & 2008--09 & all \\
    \midrule
    \texttt{old\_noncrisis} (2004--06)        & 39.4 & 39.9 & 43.8 & 46.3 & 44.7 & 47.8 \\
    \texttt{dispersed\_noncrisis} (2004--06, 2016) & 41.8 & 41.2 & 45.1 & 49.2 & 46.7 & 49.1 \\
    \texttt{recent\_noncrisis} (2023--25)     & \textbf{44.8} & \textbf{43.4} & 46.3 & \textbf{49.6} & \textbf{47.3} & \textbf{49.7} \\
    \texttt{crisis\_gfc} (2008--10)       & 41.4 & 42.0\rlap{$^\dagger$} & 44.3 & 45.9 & 49.5\rlap{$^\dagger$} & 47.8 \\
    \texttt{crisis\_covid} (2020--21)     & 48.4\rlap{$^\dagger$} & 40.5 & 45.2 & 50.4\rlap{$^\dagger$} & 43.3 & 47.1 \\
    \texttt{crisis} (2008--10, 2020)      & 48.6\rlap{$^\dagger$} & 41.3\rlap{$^\dagger$} & 45.8 & 53.0\rlap{$^\dagger$} & 47.6\rlap{$^\dagger$} & 49.0 \\
    \texttt{mixed} (all years)            & 48.4\rlap{$^\dagger$} & 43.5\rlap{$^\dagger$} & \textbf{47.4} & 51.4\rlap{$^\dagger$} & 46.8\rlap{$^\dagger$} & 49.6 \\
    \bottomrule
  \end{tabular}
  \caption{Macro-F1 ($\times$100) under matched size ($n{=}12{,}000$) and label distributions
  (three-seed means; primary fixed recipes, Ruri at $1{\times}10^{-5}$, Sect.~\ref{sec:setup}).
  Rows are training conditions, with their training years in
  parentheses, and columns are evaluation periods: 2020, 2008 and
  2009 pooled (2008--09), and the whole stream from January 2000
  to June 2026 (``all'').
  $^\dagger$: training years overlap the target
  event (not event-held-out; ``all'' pools the whole stream, so
  it has no single target event and no marks). Bold: best
  event-held-out per column, plus best in ``all'', among the
  conditions shown; the three \texttt{topup} mixtures are in
  Table~S6. Contrasts with intervals:
  Table~\ref{tab:seedext}}
  \label{tab:crossshock}
\end{table*}
\begin{table}[t]
  \centering\small
  \setlength{\tabcolsep}{5pt}
  \begin{tabular}{@{}llccc@{}}
    \toprule
    & & \multicolumn{2}{c}{Primary recipe} & Selected recipe \\
    \cmidrule(lr){3-4} \cmidrule(l){5-5}
    Contrast & Encoder & 3-seed (reg.) & 5-seed & 5-seed \\
    \midrule
    \multicolumn{5}{@{}l}{\emph{Event holdout: recent $-$ other crisis}} \\
    GFC$\to$COVID & BERT & $+3.4$ {\scriptsize$[+2.1,+4.9]$} & $+4.2$ {\scriptsize$[+1.8,+6.6]$} & $+2.3$ {\scriptsize$[+0.4,+4.0]$} \\
    & Ruri & $+3.6$ {\scriptsize$[+2.7,+4.4]$} & $+2.9$ {\scriptsize$[+1.4,+4.4]$} & $+2.5$ {\scriptsize$[+0.1,+5.2]$} \\
    COVID$\to$GFC & BERT & $+2.9$ {\scriptsize$[+2.2,+3.6]$} & $+2.6$ {\scriptsize$[+1.5,+3.7]$} & $+3.0$ {\scriptsize$[+0.7,+5.1]$} \\
    & Ruri & $+3.9$ {\scriptsize$[+1.3,+6.3]$} & $+3.3$ {\scriptsize$[+0.2,+6.0]$} & $+0.8$ {\scriptsize$[-1.9,+3.3]$} \\
    \midrule
    \multicolumn{5}{@{}l}{\emph{Forward replay (pre-2020 training)}} \\
    recent $-$ GFC & BERT & $+2.4$ {\scriptsize$[+1.1,+3.8]$} & $+3.9$ {\scriptsize$[+1.9,+6.0]$} & $+0.9$ {\scriptsize$[-1.2,+2.8]$} \\
    & Ruri & $+2.4$ {\scriptsize$[+1.6,+3.2]$} & $+2.4$ {\scriptsize$[+1.2,+3.6]$} & $+0.3$ {\scriptsize$[-1.9,+2.6]$} \\
    \addlinespace[2pt]
    \multicolumn{5}{@{}l}{\emph{Forward replay: GFC mixture $-$ recent only}} \\
    25\% GFC & BERT &  &  & $+0.3$ {\scriptsize$[-1.1,+1.6]$} \\
    & Ruri &  &  & $+0.7$ {\scriptsize$[-1.4,+2.9]$} \\
    50\% GFC & BERT &  &  & $+0.6$ {\scriptsize$[-0.9,+2.3]$} \\
    & Ruri &  &  & $+0.7$ {\scriptsize$[-1.9,+3.0]$} \\
    \bottomrule
  \end{tabular}
  \caption{Recent-minus-crisis and mixture contrasts on the frozen evaluation set (macro-F1 pt, 95\% CIs); positive values favor recent data in the first two blocks and the mixture in the third. Event holdout, A$\to$B: the crisis-era training data come from crisis A and the evaluation years from crisis B, which no training set in the contrast contains. GFC$\to$COVID is \texttt{recent\_noncrisis} $-$ \texttt{crisis\_gfc} evaluated on 2020; COVID$\to$GFC is \texttt{recent\_noncrisis} $-$ \texttt{crisis\_covid} evaluated on 2008--09. Forward replay: 2017--19 data $-$ \texttt{crisis\_gfc} evaluated on 2020; the mixtures replace 25\% or 50\% of the 2017--19 data with GFC examples. Primary recipe: the fixed recipes of Sect.~\ref{sec:setup}, in the registered three-seed analysis (month-clustered CIs) and five-seed extension (month$\times$seed CIs); Ruri uses the lower rate adopted in Round~9. Selected recipe: the learning rate and number of optimizer steps chosen for each encoder on 2019 data only, from the six recipes of Sect.~\ref{sec:rolling} (BERT $5\times10^{-5}$, Ruri $10^{-5}$, both 376 steps), five seeds, months resampled jointly and runs independently; these intervals are unadjusted. After Bonferroni adjustment for the four selected-recipe event-holdout contrasts (98.75\%), all four intervals include zero. Columns are not tested against each other, and the selected-recipe forward and mixture runs also differ from the primary runs in sampling and batching. Month-clustered five-seed CIs: Table~S3}
  \label{tab:seedext}
\end{table}

\subsection{The registered hypothesis passes under instance holdout}
\label{sec:apparent}
Our pre-registered comparison asked whether
\texttt{crisis} (2008--10 +
2020) beats \texttt{recent\_noncrisis} (2023--25) on the pooled shock
years (2008, 2009, 2020). It held out evaluation
\emph{instances} but not shock \emph{years}: training data
included the evaluated events. The registered bar required
\texttt{crisis} to lead by $\geq$2 macro-F1 points with a CI
excluding zero. It passed: $+2.60$
(BERT; comment-level bootstrap 95\% CI $[+1.14,+4.19]$)
and $+5.27$ (Ruri; $[+3.06,+7.40]$).
Month-clustered resampling (the Round-2+
protocol) leaves the points unchanged and widens the
intervals to $[+0.11,+5.06]$ (BERT) and $[+2.23,+8.71]$
(Ruri), so it would still have passed. Two
confounds hid inside this result: the models had seen the shock
\emph{distributions}, and label-distribution balancing silently
produced
unequal sizes: \texttt{crisis} trained at $1.7\times$ the size of
\texttt{recent\_noncrisis} (29{,}791 vs.\ 17{,}920).

\subsection{The advantage does not survive controls}
\label{sec:crossshock}

Table~\ref{tab:crossshock} shows the same comparison with the target
event excluded from training and sizes matched. Under these
primary recipes the pre-registered direction reverses. On 2020 (GFC$\to$COVID: GFC-era training
evaluated on the held-out COVID shock), \texttt{crisis\_gfc} trails
\texttt{recent\_noncrisis} by $3.4$ macro-F1 points for BERT and
$3.6$ for Ruri; with the events swapped (COVID$\to$GFC),
\texttt{crisis\_covid} trails on 2008--09 by $2.9$ (BERT) and
$3.9$ (Ruri). These are retrospective source comparisons: on 2008--09, the
2023--25 comparator is more recent in collection date but farther
from the evaluation period than 2020--21. Only the forward
rolling-origin comparison below evaluates the value of newer
data available before the target shock. The retrospective
contrasts' intervals exclude zero
under the registered three-seed analysis and under
month$\times$seed resampling at five seeds
(Table~\ref{tab:seedext}); Sect.~\ref{sec:rolling} repeats them
under the 2019-selected recipes.

\texttt{dispersed\_noncrisis}, which contains
neither event, has a slightly
higher 2020 point estimate than \texttt{crisis\_gfc} for both
encoders (Table~\ref{tab:crossshock}; no equivalence test), motivating
the age analysis (Sect.~\ref{sec:rolling}).
Repeating the \emph{original} pooled
comparison with newly trained, size-matched models shrinks it to
$+1.15$ $[-1.02,+2.93]$
(BERT) and $+1.87$ $[-0.50,+4.27]$
(Ruri), no longer clearing the registered bar; adding event
holdout on top turns it negative (Table~\ref{tab:crossshock}). Both size
imbalance and event overlap contributed: every condition whose
\emph{training set} contains 2020--21 data (the $\dagger$ cells)
has a higher 2020 point estimate than \texttt{recent\_noncrisis},
by 3.6--3.8 points for BERT and 0.8--3.4 for Ruri. The
interventions, however, change composition wholesale and do not
form an additive decomposition
(Fig.~\ref{fig:decomp}). Even same-event data is not
uniformly decisive under the primary recipes: on 2008--09,
\texttt{crisis\_gfc} is above \texttt{recent\_noncrisis} for
Ruri (49.5 against 47.3) but below it for BERT (42.0 against
43.4; Table~\ref{tab:crossshock}).

On the full 26.5-year stream TOST ($\pm$1pt) establishes
\texttt{crisis} $-$ \texttt{recent\_noncrisis} equivalence for
neither encoder ($-0.56$ $[-1.31,+0.18]$ BERT; $-0.74$
$[-1.34,-0.16]$ Ruri, 90\% CIs), and this pooled comparison
does not value adding crisis data to a recent archive.

\subsection{How far does the reversal hold?}\label{sec:rolling}\label{sec:newchecks}
\paragraph{Forward replay.}
Event holdout permits training on data that postdates the target
shock. The rolling-origin replay instead restricts supervised
training to pre-2020. Under the primary recipes, recent 2017--19 data outperforms the
2008--10 GFC archive: the five-seed advantages are 3.9 macro-F1
points for BERT and 2.4 for Ruri, and their month$\times$seed
intervals exclude zero (Table~\ref{tab:seedext}). Excluding the 859 evaluation comments
that have a normalized duplicate in the training pool preserves
the advantage: $+3.9$ $[+2.4,+5.3]$ for BERT and $+2.1$
$[+1.3,+2.9]$ for Ruri (Sect.~S4). Thus this comparison does not depend on
supervised examples postdating the target shock.

\paragraph{Strict replay.}
Both primary encoders were pretrained on post-2020 text.
The strict replay therefore uses a 2019 encoder and a pre-2020
training label distribution. Its recent-data advantage is only
$+0.8$pt, with a 2020 interval of $[-0.1,+1.6]$.
The five training conditions score 35.2--36.0 macro-F1 and
predict mainly the middle classes. This weak operating point
and an interval crossing zero make the result directional
support, not decisive confirmation without encoder hindsight.
The TF-IDF comparison has the same sign, again with an
interval that includes zero ($+0.25$ $[-0.69,+1.34]$).

\begin{figure*}[t]
  \centering
  \includegraphics[width=\textwidth]{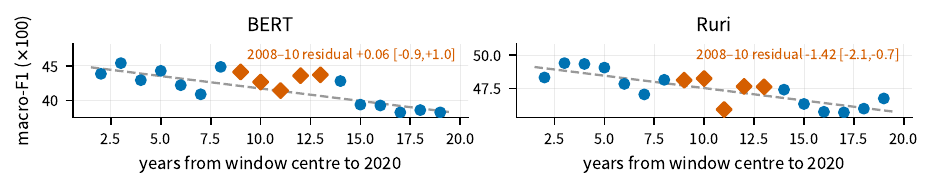}
  \caption{No positive age-adjusted premium is detected for the registered 2008--10 archive. Each point is a
  three-year window (matched $n$ and label distribution) evaluated on 2020:
  blue dots are GFC-free (not necessarily calm) windows, orange
  diamonds overlap the GFC, and the dashed line is fitted only to
  the GFC-free windows; in-panel annotations give the held-out
  2008--10 residuals}
  \label{fig:agecurve}
\end{figure*}

\paragraph{Recipes selected on 2019.}
The comparisons above use the primary fixed recipes. For the
forward comparison, we vary three learning
rates and two optimization lengths, select one shared recipe per
encoder on 2019, and then evaluate all six recipes on 2020, with
12,000 examples and identical pre-2019 class counts throughout.
Sampling and batching differ from the primary runs, so changes
from their point estimates cannot be attributed to learning rate
alone. 2019 selects 376 steps for both encoders, with BERT LR
$5\times10^{-5}$ and Ruri LR $10^{-5}$. Neither selected
recipe establishes a recent-over-GFC advantage at five seeds
(Table~\ref{tab:seedext}). Across the twelve encoder--recipe cells at three seeds, recent
data have the higher point estimate in twelve on 2019 (seven
intervals above zero) and eleven on 2020 (one); the recent window also
shifts by a year, so these counts describe the grid rather than
test a year effect. Online Resource~1, Sect.~S7,
reports every recipe in both years, and the event-holdout
repetition and the mixtures described next, with their
sensitivities.

We also repeated both event-holdout directions under the
selected recipes, with training samples rebuilt by the original
procedure (five seeds). All four
recent-minus-other-crisis estimates are positive
(Table~\ref{tab:seedext}). Unadjusted
95\% intervals exclude zero except for Ruri's COVID$\to$GFC, but
none does after adjustment for four comparisons, and Ruri's
GFC$\to$COVID interval includes zero under block resampling. No
difference from the primary-recipe contrasts is established.
These retrospective comparisons use 2023--25 recent data and do
not establish an advantage in the pre-2020 forward setting.
Under both recipe sets, then, no event-held-out comparison
restores the registered crisis-data margin; only the primary
recipes establish a recent-data advantage.

\paragraph{GFC mixtures.}
We also replace 25\% or 50\% of recent data with GFC examples,
comparing against recent-only and same-ratio non-GFC mixtures
at fixed size, class counts and steps.
All eight mixture intervals include zero even before
multiplicity adjustment, so neither ratio establishes an
improvement over recent-only training or the matched non-GFC
mixture for either encoder. Mixture value remains unresolved;
these results do not establish no effect or equivalence.

\paragraph{Age curve.}
We compare the registered 2008--10 archive with an age
curve over eighteen matched three-year pre-2020 windows
(Fig.~\ref{fig:agecurve}). Fitting on the thirteen GFC-free
windows places that archive at the linear trend for BERT and
slightly below it for Ruri: its held-out residual is $+0.06$
$[-0.9,+1.0]$ for BERT and $-1.42$ $[-2.1,-0.7]$ for Ruri under
the linear fit, and $-1.5$ $[-2.8,+0.0]$ and $-0.9$
$[-1.9,+0.2]$ under a natural spline. None of the registered
linear and spline specifications detects a positive premium for
2008--10 (further specifications: Table~S2).
Partially overlapping windows have
positive BERT residuals, so this finding does not extend to
every archive containing crisis years. Stratifying the whole
pre-2020 archive is also inconclusive against recent-only
training (43.4 against 43.8 for BERT and 48.3 against 48.3 for
Ruri on 2020); equivalence is not established. These analyses use
the primary recipes.

\paragraph{Pre-registered probes.}
Round 1 registered two further probes
(Table~\ref{tab:trail}). The first asked whether terms whose
polarity reverses between the deflationary and inflationary eras
carry the cross-era gap. It failed: the first run found 18 such
terms against a bar of 20 (38 under the standard 2000--2012
deflation period, a boundary the gate had not fixed), and
deleting all 38 changes the gap by $+0.07$ points
$[-0.28,+0.41]$, indistinguishable from deleting
frequency-matched control terms ($-0.02$ $[-0.24,+0.20]$). The
second asked whether zero-shot LLMs are flat over time and show
no discontinuity at their training cutoff. It passed in Round 1,
but flatness did not survive correcting the prompt and the
evaluation split: the standard deviation of yearly accuracy rose
from 2.3 and 2.7 points to 3.9 and 4.0, above the 3.1-point
encoder reference, and we retract that claim. No discontinuity
appears at the approximate cutoff (before minus after: $+0.2$
$[-2.9,+3.3]$ for Qwen3-8B, $-1.5$ $[-5.7,+2.5]$ for Qwen3-4B).
The generative-model experiments address zero-shot performance,
prompt sensitivity and example selection; their few-shot results
do not establish a recency advantage (examples from ten years
earlier score 43.8 macro-F1 against 44.3 for same-month
examples), and the matched-data reversal concerns the two
fine-tuned encoders (Sects.~S10.1
and~S11).

\subsection{What recency may contain}\label{sec:source}
We cannot identify what the recent-data advantage consists of.
The survey is a panel without respondent IDs, so we hold out
regions or occupations at matched $n{=}9{,}200$ (GFC versus
2017--19 training; three folds and three seeds) and compare
against a control that keeps them. No contrast shows the
recent$-$GFC gap shrinking under exclusion: the change is $+2.0$
points for BERT on both axes (one of four unadjusted intervals
excludes zero) and $-0.7$ and $-0.1$ for Ruri (intervals include
zero). Under exclusion BERT favors recent data on both axes and
Ruri's contrasts are inconclusive; without exclusion, the gap at
this size is inconclusive for both encoders. Exclusion also
changes vocabulary and within-era composition, and the control
was designed after the holdout results were seen. These
exploratory contrasts therefore neither attribute the advantage
to respondent continuity nor rule it out
(Sect.~S9). The reversal in
Table~\ref{tab:seedext} does not depend on which it is.

\paragraph{Aggregate error.}
Under the original five-seed rolling comparison, recent training
also reduces sample-DI MAE from 8.20 to 6.12 for BERT and from
7.22 to 4.74 for Ruri. These aggregates use the same 200
evaluation comments per month, not the official DI.

\subsection{A second example: label budgets and optimizer
steps}\label{sec:mixture}
Prequential replay incorporates only labels already observed.
Here a second data conclusion, how many labels an update needs,
changes once a training control is matched.

\paragraph{Acute-phase updating.}
After incorporating January--March 2020, the all-labels update
improves April--December performance by 4.9 points for BERT and
3.7 for Ruri at five seeds (three seeds:
Table~\ref{tab:budget}). January-only updating can hurt: using
all January labels reduces BERT's score by 2.5 points. The
advantage over adding the same number of older examples is
positive for BERT under the registered analysis but crosses zero
under joint month and run uncertainty, is inconclusive for Ruri,
and is inconclusive for both encoders at $k{=}6$. The
three-month update's gains on 2021 are inconclusive. These
results support an acute-phase benefit, not a general monthly
schedule. Here $k$ counts observed months from January
2020, not time since shock onset.

\paragraph{Labels and optimization.}
Under fixed epochs, smaller budgets receive fewer optimizer
steps. Matching all budgets to the all-labels step count
increases the $k{=}3$, 50-label/month gains for both encoders,
and the remaining difference from the all-labels update is
inconclusive (Table~\ref{tab:budget}). Small budgets can improve
performance under the default schedule too; neither stable
recovery across phases nor equivalence to the full update follows
from a nonsignificant difference. The full sample retains a
detectable advantage over step-matched 250/month only for BERT at
$k{=}3$ ($+1.4$ $[+1.1,+1.7]$; Ruri's interval includes zero),
and over step-matched 50/month for both encoders at $k{=}6$
(BERT $+3.2$ $[+2.0,+4.2]$, Ruri $+2.5$ $[+1.4,+3.3]$). Label efficiency therefore depends
on budget, schedule and encoder; our earlier claim that a few
hundred examples carry most of the value conflated retrospective
sampling with early label arrival (Table~\ref{tab:trail}). The
mechanism controls (not an additive decomposition)
and every budget and phase are in Sects.~S6.1
and~S8.

\begin{table}[t]
  \centering\small
  \setlength{\tabcolsep}{3pt}
  \begin{tabular}{@{}lcc@{}}
    \toprule
    & BERT & Ruri \\
    \midrule
    \multicolumn{3}{@{}l}{\emph{Gain over the no-update base}} \\
    all labels & $+5.3$ {\scriptsize$[+1.1,+8.8]$} & $+3.3$ {\scriptsize$[+0.7,+5.9]$} \\
    50/mo, default steps & $+2.9$ {\scriptsize$[+1.0,+4.4]$} & $+2.0$ {\scriptsize$[+0.2,+3.8]$} \\
    50/mo, matched steps & $+5.1$ {\scriptsize$[+2.4,+7.2]$} & $+3.0$ {\scriptsize$[+0.6,+5.4]$} \\
    \midrule
    \multicolumn{3}{@{}l}{\emph{Differences}} \\
    all $-$ 50/mo (matched) & $+0.2$ {\scriptsize$[-1.3,+1.7]$} & $+0.3$ {\scriptsize$[-0.6,+1.3]$} \\
    \textsc{covid} $-$ \textsc{old} add & $+3.9$ {\scriptsize$[+0.4,+7.1]$} & $+1.8$ {\scriptsize$[-0.6,+4.3]$} \\
    \bottomrule
  \end{tabular}
  \caption{Updating after three observed months ($k{=}3$):
  macro-F1 pt on the remaining 2020 months, registered three
  seeds, month-clustered 95\% CIs. ``Matched steps'' repeats the
  50-label/month sample to the all-labels optimizer-step count.
  \textsc{covid}$-$\textsc{old} add compares adding the observed
  months with adding the same number of pre-2020 examples. Other
  budgets, $k{=}6$ and five-seed intervals:
  Tables~S1 and~S3}
  \label{tab:budget}
\end{table}

\subsection{A check on the survey's outlook task}\label{sec:future}
Each month the same respondents also rate the outlook for
conditions two to three months ahead on the same five-level
scale and give a reason (365{,}777 instances in the same
snapshot). After the analyses above, we asked whether the
pattern recurs on this second task: an instance-holdout lead for
crisis-era data that clears the two-point bar, and that no
longer does once sizes are matched and the target event is held
out. The outlook task has no registered hypothesis. Having seen
only its column names and overall label counts, we fixed the
protocol, eight primary contrasts, the bar of
Sect.~\ref{sec:apparent} and an interpretation map before training
(Sect.~S12). The design repeats the comparisons
of Sects.~\ref{sec:apparent} and \ref{sec:crossshock} for both
encoders under the primary recipes, with five seeds,
month$\times$run intervals and a new frozen evaluation set drawn
by the same procedure. A prespecified size rule set the matched
comparisons to $n{=}11{,}000$, because one class is too rare in
2008--10 to support 12{,}000.

\begin{table}[t]
  \centering\small
  \setlength{\tabcolsep}{3pt}
  \begin{tabular}{@{}llcc@{}}
    \toprule
    Comparison & Eval.\ years & BERT & Ruri \\
    \midrule
    Instance holdout (unequal $n$) & 2008--09, 2020 & $-0.94$ {\scriptsize$[-2.59,+0.65]$} & $+0.69$ {\scriptsize$[-2.45,+3.68]$} \\
    Matched $n{=}11{,}000$ & 2008--09, 2020 & $+0.42$ {\scriptsize$[-0.83,+1.68]$} & $+0.79$ {\scriptsize$[-1.27,+2.90]$} \\
    Event holdout, GFC$\to$COVID & 2020 & $-0.44$ {\scriptsize$[-1.27,+0.43]$} & $-3.19$ {\scriptsize$[-6.11,-0.44]$} \\
    Event holdout, COVID$\to$GFC & 2008--09 & $-0.71$ {\scriptsize$[-2.00,+0.41]$} & $-1.10$ {\scriptsize$[-3.21,+1.93]$} \\
    \bottomrule
  \end{tabular}
  \caption{Outlook task: crisis-era source minus \texttt{recent\_noncrisis} (macro-F1 pt, five seeds, month$\times$run 95\% CIs, primary fixed recipes). Positive values favor the crisis-era source, the reverse of the sign convention in Table~\ref{tab:seedext}. The crisis-era source is \texttt{crisis} in the first two rows, \texttt{crisis\_gfc} for GFC$\to$COVID and \texttt{crisis\_covid} for COVID$\to$GFC. No comparison clears the bar of a lead of at least two points with an interval excluding zero. Intervals adjusted for the eight contrasts and all auxiliary analyses: Sect.~S12}
  \label{tab:future}
\end{table}

The pattern is not confirmed (Table~\ref{tab:future}). Under
instance holdout the crisis-minus-recent difference is $-0.94$
$[-2.59,+0.65]$ for BERT and $+0.69$ $[-2.45,+3.68]$ for Ruri,
so the starting advantage does not clear the bar for either
encoder. With no passing result for the controls to act on, the
prespecified reading is that the current-conditions finding is
not shown to extend to this task. At matched sizes and under
event holdout, crisis-era data clears the bar in none of the six
comparisons. In one of them, Ruri's GFC$\to$COVID direction,
recent data leads with a 95\% interval excluding zero ($-3.19$
$[-6.11,-0.44]$), though not after adjustment for the eight
contrasts; the other five intervals include zero.

These outcomes do not establish that crisis-era data lacks an
advantage on the outlook task: Ruri's instance-holdout interval
includes $+2$. Nor do we explain why the starting advantage is
not observed. Unlike the registered analysis, the
instance-holdout training set for \texttt{crisis} is here the
smaller one (22{,}108 against 25{,}031 instances), and we do not
separate this from other differences between the tasks. The
check shares respondents, months and regions with the
current-conditions task, so it is a second task of one survey
and not an independent replication.

\section{Discussion}
\paragraph{What is established in this setting.}
No matched, event-held-out comparison we ran clears the
registered crisis-data bar, under either recipe set. The reversal
is established only under the primary fixed recipes, in both
directions. Under the
2019-selected recipes, the retrospective
event-holdout estimates remain positive, but none excludes zero
after adjustment, and their differences from the primary-recipe
contrasts are inconclusive: neither a recipe effect nor recipe
invariance is established. In the forward comparison, neither
selected recipe establishes a recent-data advantage, while
primary-recipe references within the new protocol yield a
positive BERT margin and an inconclusive Ruri margin; interval
decisions alone do not establish that recipe contrasts differ. Neither GFC
mixture establishes improvement over recent-only or matched
non-GFC mixtures. The registered 2008--10 window has no detected
age-adjusted premium, while partially overlapping windows can
behave differently.

\paragraph{Scope of the case.}
Two shock events in one country, language and task cannot rank
training sources in general. The outlook-task check does not
widen that scope: the instance-holdout advantage does not clear
the bar there, so the sequence of a pass followed by a failure
under controls is documented for the current-conditions task
only, while no controlled comparison on either task clears the
crisis-data bar (Sect.~\ref{sec:future}). What carries over to other
settings is the procedure: here a registered comparison that
passed its bar fails it once established controls are applied,
and how far the conclusion then reverses is itself conditional
on the training recipe.

\paragraph{What recency may contain.}
These results do not isolate linguistic change from panel,
occupation or stylistic continuity; neither strict replay nor
group holdouts identifies those contributions fully
(Sect.~\ref{sec:source}). The comparison is therefore operational: it
concerns which archive to train on, not why a nearer archive
helps.

\paragraph{What adaptation results support.}
The update analysis supports an acute-phase benefit with the
limits listed in Sect.~\ref{sec:mixture}, which preclude a general
recommendation to retrain every month. A more directly
supported lesson: before attributing failure to too few labels,
compare budgets at the same optimizer-step count.

\paragraph{For evaluation practice.}
The study illustrates why data-selection claims under temporal
shift should be checked at matched training sizes, with the
target event excluded, with chronological training and
pretraining constraints where feasible, and under training
recipes chosen without the test period. Months and training runs
supply distinct sources of uncertainty; neither substitutes for
additional shock events. A time-stamped language resource can
make these checks routine if its documentation names the events
it covers and its standard splits hold out events and periods as
well as instances.

\section{Conclusion}
On Japan's Economy Watchers Survey, a registered crisis-data
advantage does not survive matching training composition and
holding out the target event: no comparison we ran under these
controls restores it, with either recipe set. The ranking reverses in both directions under the
primary recipes. Recipes selected on 2019 retain positive point estimates in all
four retrospective comparisons, but the adjusted intervals do not
establish superiority, differences from the primary-recipe
contrasts remain inconclusive, and neither encoder establishes a
forward recent-data advantage. Source rankings must therefore be
read with their evaluation and training conditions.

The secondary results carry the same caution. Replacing a
quarter or half of the recent training data with GFC examples
does not establish an improvement over recent data alone.
Holding out regions or occupations neither attributes the
recent-data advantage to the continuity of the respondent panel
nor rules that out. Updating with newly arriving labels helps in
the acute phase of the shock, but the evidence does not extend
to a general update schedule, and small label budgets can look
insufficient because they receive fewer optimizer steps. A
prespecified check on the survey's outlook task does not confirm
the pattern, because the instance-holdout advantage does not
clear the bar there.

Several questions are left for future work. The survey is
extended every month, so months published after the snapshot
used here provide a prospective test set, and evaluating the
frozen comparisons on them is the intended independent check.
Two shocks cannot rank training sources; the same controls need
to be applied to further events, in this survey as they occur
and in other time-stamped resources and languages. Larger models and a
wider recipe search would show under which training conditions
the reversal is established. Finally, why the instance-holdout advantage
is not observed on the outlook task remains open.

\backmatter

\bmhead{Supplementary information}
Online Resource~1 holds protocol and reproducibility details,
full-precision and per-seed tables, sensitivity analyses,
secondary probes and the round-by-round registration record.
Section, table and figure numbers with the prefix S refer to it.
Online Resource~2 is an archive holding the
identifiers of the frozen evaluation instances, per-experiment
aggregate results and the registration documents of each round. Both
are available at \url{https://doi.org/10.5281/zenodo.25556852}.

\section*{Statements and Declarations}

\bmhead{Funding}
The author received no specific funding for this work.

\bmhead{Competing interests}
The author has no competing interests to declare that are relevant to the content of this article.

\bmhead{Ethics approval}
The study analyzes a public statistical survey whose published
comments are anonymized; it involved no interaction with human
participants, and no ethics approval was sought. We do not
attempt to re-identify respondents. Apart from the two short
example comments in Sect.~\ref{sec:data}, which are quoted from the
public distribution, no survey text is reproduced.

\bmhead{Data availability}
The Economy Watchers Survey is conducted and published by the
Cabinet Office of Japan. The analyses use its public
redistribution on Hugging Face
\citep[][CC~BY~4.0]{suzuki-sakaji-2025-ews} at the snapshot
identified in Online Resource~1, Sect.~S3. The
identifiers of the frozen evaluation instances, per-experiment
aggregate results and the registration documents of each round,
with their freeze dates, are provided in Online Resource~2. The
per-run prediction files are not included there because of their
size; they are available from the corresponding author on
reasonable request.

\bmhead{Code availability}
The analysis code is available from the corresponding author on
reasonable request.

\bmhead{Use of AI tools}
A large language model assistant (Claude, Anthropic) was used
under the author's direction to write and run the analysis code,
to draft the registration documents, and to draft and revise the
text of this article and of Online Resource~1. The author set
the research questions, approved each registered protocol before
it was run, decided how the results are interpreted, and takes
responsibility for all content. The reported numbers were
checked against the stored outputs with scripts. The Qwen3 models
evaluated in the article are objects of study, not writing tools.

\begin{appendices}

\section{The registration trail at a glance}\label{app:trailtable}
Table~\ref{tab:trail} lists the nine rounds, what each one found
and how the claims changed. The round-by-round account is in
Sect.~S1.

\begin{table}[!ht]
  \centering\scriptsize
  \setlength{\tabcolsep}{3pt}
  \newcolumntype{R}[1]{>{\raggedright\arraybackslash}p{#1}}
  \begin{tabular}{@{}clR{4.8cm}R{4.1cm}@{}}
    \toprule
    Rd. & Analyses & Key outcome & Claim change \\
    \midrule
    1 & E1--E5 (G1--G3) & G1 (crisis $>$ recent, instance holdout) and G3 (LLM flatness, cutoff) pass; G2 (flip terms) fails & --- \\
    \addlinespace[2pt]
    2 & E6--E8 & headline sign flips under event holdout + matched $n$; flatness breaks under corrected protocol & crisis advantage $\to$ recency; flatness retracted \\
    \addlinespace[2pt]
    3 & E9--E10 & reversal holds under rolling origin; prequential replay qualifies speed claims & retrospective-sampling speed claim retracted \\
    \addlinespace[2pt]
    4 & E12--E13 & direction replicates under pre-2020 encoder and label distribution & gain read as label-distribution shift + optimization (v1) \\
    \addlinespace[2pt]
    5 & E16--E19$^\dagger$ & step-matching rescues 50/month (BERT); prior-matched update keeps gain; crisis window on age curve; Ruri margins $\to$ run uncertainty & budget claim retracted; prior attribution withdrawn (v2) \\
    \addlinespace[2pt]
    6 & E20--E21 & no advantage detected for COVID text at matched label distribution; pre-2020 label distributions make estimates conservative & semantic attribution withdrawn; channels read as redundant (v3) \\
    \addlinespace[2pt]
    7 & E22 & interaction sub-additive for BERT only; all four TOSTs fail & redundancy scoped to BERT; equivalence phrasing withdrawn \\
    \addlinespace[2pt]
    8 & E23 & interaction persists under a class-weighted implementation (fixed unique texts) for BERT; null for Ruri & sub-additivity not a multiplicity artifact; read as operational interaction; analysis locked \\
    \addlinespace[2pt]
    9 & Ruri lr amendment$^\ddagger$ & full Ruri arm re-run at the lower backbone benchmark rate; event holdout (both directions), rolling origin and preq.\ $k{=}3$ become conclusive in BERT's direction; \textsc{covid}$-$\textsc{old} stays inconclusive; run variation decreases in three conditions & recipe-sensitive evidence; both settings retained; lock re-instated \\
    \bottomrule
  \end{tabular}
  \caption{The registration trail at a glance. Round 1 is the
  original preregistration. Every later round is a \emph{registered
  reanalysis}: gates, statistics,
  and an interpretation map committing each outcome to a specific
  revision were frozen after seeing earlier results and before
  running, on the same frozen evaluation set; they are not
  independent confirmatory tests. $^\dagger$Seed extensions are disclosed
  sensitivity analyses and do not re-gate the registered
  three-seed judgments. $^\ddagger$A registered rate amendment,
  recorded as a repair: its scope, reporting rule and
  interpretation map were frozen before any lower-rate result
  existed, and the round reports the original $3{\times}10^{-5}$ results
  regardless of outcome (Sect.~\ref{sec:setup}). The
  frozen gate document of each round, with its freeze date, is
  among the registration documents in Online Resource~2;
  that record also logs three intervening wording-only review
  rounds, so the Round-9 repair document is \texttt{round12.md}
  there}
  \label{tab:trail}
\end{table}
\FloatBarrier

\end{appendices}

\emergencystretch=3em
\bibliography{references}

\end{document}